\documentclass[runningheads]{llncs}
\usepackage[T1]{fontenc}
\usepackage{graphicx}
\usepackage{amsmath,amssymb}
\usepackage{multirow}
\usepackage{xcolor}
\begin{document}
\title{GC-CLIP: Deriving the Contrastive Score from a Learned Gaussian Coupling for Medical Vision–Language Models}
\titlerunning{GC-CLIP}
%
%

\author{Md Rakibul Haque\inst{1,2} \and
KM Arefeen Sultan\inst{1,2} \and
Tushar Kataria\inst{1,2} \and
Shireen Elhabian\inst{1,2}}
\authorrunning{M. R. Haque et al.}
\institute{Kahlert School of Computing, University of Utah \and
Scientific Computing and Imaging Institute, University of Utah}

\maketitle             

\begin{abstract}

Medical images and their reports share clinical information, but each also contains information absent from the other. This shared information is central to image--report matching and identifying which visual features language can describe. Cosine similarity, commonly used for both tasks, leaves cross-modal dependence implicit, providing no explicit measure of dimension-wise sharing or feature predictability from text. This limitation is particularly relevant to sparse autoencoders (SAEs), where nearest-concept naming assigns semantic labels without establishing whether features are supported by language.
To address this limitation, we introduce Gaussian-Coupled CLIP (GC-CLIP), which explicitly models the joint distribution of image and text embeddings and derives their pointwise mutual information (PMI) as the matching score, motivated by its relationship to optimal contrastive scoring. Modality-specific normalizing flows transform embeddings toward standard Gaussian marginals, while a learned diagonal Gaussian coupling captures cross-modal dependence through one correlation per latent dimension. Under this model, PMI admits an exact, temperature-free, closed-form expression incorporating dimension-specific dependence. The learned coupling further yields an analytical nameability criterion quantifying cross-modal predictability along SAE decoder directions and a PMI-derived score for assigning semantic names.
With identical encoders and training budgets, GC-CLIP improves retrieval R-sum over CLIP from 264.7 to 282.7 on  MIMIC-CXR, zero-shot Open-I R-sum from 61.9 to 67.9, and CheXpert AUROC from 0.834 to 0.849 across three seeds. Medical language model verification against reports shows improvements in report-supported naming of 2.1--6.1 percentage points across MIMIC-CXR, Open-I, and ReXGradient.

\end{abstract}


\section{Introduction}

Contrastive vision--language pretraining learns image and text representations by distinguishing matched pairs from mismatched ones~\cite{radford2021clip}, and in medical imaging it underpins report retrieval, zero-shot classification and label-efficient learning~\cite{zhang2022convirt,huang2021gloria,wang2022medclip,you2023cxrclip,zhang2023biomedclip}. Medical images and their reports, however, share only part of their information: reports selectively describe clinical findings, while images also carry variation that is never reported, from patient positioning to acquisition settings. This distinction is particularly relevant in chest radiography, where models can exploit acquisition-related shortcuts rather than pathology~\cite{degrave2021shortcuts}. The shared information therefore determines both whether an image and a report match and which visual features language can meaningfully describe.

Standard CLIP prescribes cosine similarity as the matching score and learns embeddings that make it effective. This geometric score leaves cross-modal dependence implicit: zero cosine similarity indicates orthogonality, without establishing whether a visual feature is supported by language. The model therefore provides no explicit estimate of how strongly each embedding dimension is shared between image and report. This limits both matching and interpretation. During matching, dimensions are combined without explicit dependence-based weights to distinguish shared information from modality-specific variation. During interpretation, nearest-concept similarity assigns feature names without establishing whether those names have sufficient language support.
This missing measure of language support is especially consequential when interpreting automatically discovered visual features. Concept bottleneck models begin with human-defined concepts~\cite{koh2020cbm}, but label-free variants use CLIP to associate images with text concepts~\cite{oikarinen2023labelfree}. Other approaches extract concepts from neurons in medical image models~\cite{gong2025concepts} or discover sparse-autoencoder (SAE) features without annotations~\cite{cunningham2024sae}. For these discovered features, interpretation requires establishing both whether a feature admits a meaningful description and which description fits it. Naming an SAE feature by its highest-cosine text concept~\cite{rao2024dncbm,bhalla2024splice,haque2026medconcept} addresses only the second question: it always selects a candidate, even when every candidate is weakly associated with the feature. Features capturing acquisition shortcuts can therefore receive names alongside features with strong report support. The dependence information missing from matching is thus also missing from naming. Quantifying how strongly each dimension is shared would provide a common basis for down-weighting unshared variation during matching and withholding names from visual features unsupported by reports.

A model that quantifies language support for visual features could also provide a principled matching score. Pointwise mutual information (PMI) measures how much more likely an image and report are to occur together than independently, expressed as a log ratio. Under standard negative-sampling assumptions, PMI provides an optimal contrastive score~\cite{oord2018cpc,poole2019variational}. Recent methods approximate it through flexible similarities~\cite{uesaka2025wpse,yoshida2025kmeclip}, motivating scores beyond cosine. Explicit probabilistic approaches offer complementary tools.
Probabilistic embeddings capture per-sample uncertainty~\cite{upadhyay2023probvlm}, while deep CCA and its retrieval extensions~\cite{andrew2013dcca,dorfer2018cca} learn representations that maximize cross-modal correlation. Variational copula models~\cite{wu2025copula} model cross-modal dependence for multimodal alignment, while Gaussian-coupled normalizing flows~\cite{butakov2024mi} enable mutual information estimation. We build on these foundations to derive a closed-form PMI score, with an independent-co-occurrence baseline, a label-free nameability criterion, and a dependence-aware semantic naming rule. Unlike these approaches, GC-CLIP exploits the same learned dependence structure for both contrastive alignment and semantic interpretation. This criterion complements concept extraction in MedSAE~\cite{renzulli2025medsae} and SCoCCA~\cite{gordon2026scocca} by assessing language support before assigning feature names (Table~\ref{tab:properties}).

\begin{table}[t]
\centering
\caption{Properties of related methods, from each paper. \checkmark: yes; $\circ$: partial (approximates PMI, per-sample densities only, needs labels, or limited medical evaluation) ; blank: no; --: not applicable, as the method has no matching score of its own.}
\label{tab:properties}
\scriptsize
\providecommand{\checkmark}{$\surd$}
\setlength{\tabcolsep}{2.5pt}
\newcommand{\rh}[1]{\rotatebox{90}{\kern2pt#1\kern2pt}}

\begin{tabular}{|l|*{12}{c|}}
\hline
\textbf{Property} \hfill \textbf{Method} $\rightarrow$
& \rh{CLIP}
& \rh{CXR-CLIP}
& \rh{WPSE}
& \rh{KME-CLIP}
& \rh{ProbVLM}
& \rh{Butakov}
& \rh{Copula Align}
& \rh{Deep CCA}
& \rh{SCoCCA}
& \rh{MedConcept}
& \rh{MedSAE}
& \rh{\textbf{GC-CLIP}} \\


\hline
Score is a model's closed-form PMI
& & & $\circ$ & $\circ$ & -- & -- & -- & -- & -- & -- & -- & \checkmark \\
\hline
No temperature
& & & & $\circ$ & -- & -- & -- & -- & -- & -- & -- & \checkmark \\
\hline
Per-dimension sharing
& & & & & & \checkmark & & \checkmark & $\circ$ & & & \checkmark \\
\hline
Likelihoods
& & & & & $\circ$ & \checkmark & \checkmark & & & & & \checkmark \\
\hline
Test of which features text can name
& & & & & & & & & & & $\circ$ & \checkmark \\
\hline
Medical evaluation
& $\circ$ & \checkmark & & & & & \checkmark & & & \checkmark & \checkmark & \checkmark \\
\hline
\end{tabular}
\vspace{-1.5em}
\end{table}

We introduce Gaussian-Coupled CLIP (GC-CLIP), which models image--text dependence and uses the model's PMI as its matching score. Per-modality normalizing flows~\cite{papamakarios2021flows} map embeddings toward standard Gaussian marginals, while a Gaussian coupling learns one image--text correlation per dimension. The coupling follows probabilistic CCA~\cite{bach2005pcca} in the flow latent space, learned jointly with the encoders through contrastive and likelihood objectives . The closed-form, temperature-free score sums dimension-wise contributions governed by these correlations; zero-correlation dimensions contribute nothing, excluding unshared variation. Under fixed latent norms and equal positive correlations, it recovers cosine similarity up to scale and an additive constant. Without feature labels, the same coupling assesses which SAE features align with report-predictable dimensions and yields a closed-form naming rule. It also motivates replacing the SAE's unit-norm decoder constraint with a Gaussian prior on its atoms, matching dictionary learning to the latent distribution in the spirit of probabilistic sparse coding~\cite{olshausen1996sparse}.

On chest radiographs, with the same encoders, data and training budget as CLIP and CXR-CLIP, GC-CLIP raises MIMIC-CXR~\cite{johnson2019mimiccxr} retrieval R-sum from 264.7 and 259.0 to 282.7, averaged over three seeds, whereas fitting a linear coupling to frozen CLIP embeddings without flows gives no gain (256.6). The improvement holds zero-shot on Open-I~\cite{demner2016openi} retrieval (61.9 to 67.9) and CheXpert~\cite{irvin2019chexpert} classification (AUROC 0.834 to 0.849). When each image is explained only by its nameable features, a medical language model judge~\cite{sellergren2026medgemma15} finds GC-CLIP's concept names in the report 2.1 to 6.1 points more often than CLIP's, on MIMIC-CXR and on held-out Open-I and ReXGradient~\cite{zhang2025rexgradient} studies; without this selection, its names trail CLIP's. Our contributions are:
\begin{itemize}
\item GC-CLIP, a contrastive framework that explicitly models cross-modal dependence through Gaussian-coupled normalizing flows and derives its matching score as closed-form PMI.
\item A label-free test for SAE features language can describe, a closed-form naming rule and a Gaussian decoder prior, all derived from the coupling.
\item Evidence on chest radiographs that GC-CLIP improves multimodal alignment over CLIP and CXR-CLIP and yields more report-supported semantic interpretations.
\end{itemize}

\section{Method}
\label{sec:method}

\begin{figure}[!b]
\centering
\includegraphics[width=1.0\textwidth]{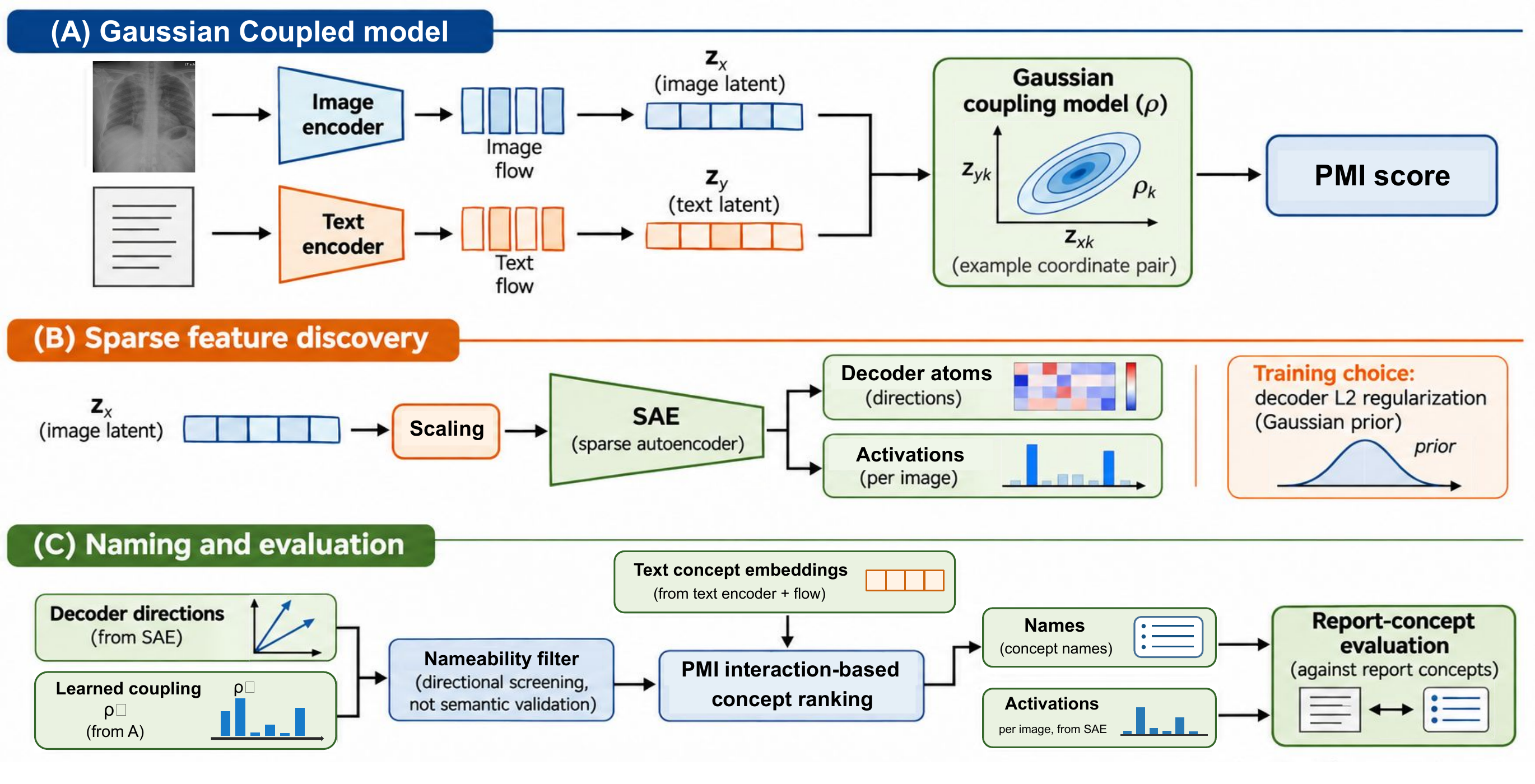}

\caption{Overview. \textbf{(A)~Coupled model:} flows Gaussianize each modality, a coupling gives each dimension its own correlation, and the score is the exact PMI. \textbf{(B)~Feature discovery:} a Gaussian-prior SAE splits image latents into atoms. \textbf{(C)~Naming and evaluation:} the coupling from (A) screens the atoms from (B), names each by the concept with the steepest PMI along it, and a judge checks the names against the report.}
\label{fig:overview}
\end{figure}

GC-CLIP has three stages that share one object, the per-dimension correlation $\boldsymbol\rho$. Flows and a coupling first model the image--text pair, which gives the PMI score and its training loss. A sparse autoencoder (SAE) then splits the image latent into feature directions. Finally $\boldsymbol\rho$, learned in the first stage, tests which directions text can describe and names them, and a judge checks the names against the reports (Fig.~\ref{fig:overview}).

{\textbf{Gaussian model of the image--text pair}:} Some dimensions describe what the report says, others unreported image details such as positioning, so each dimension gets its own degree of sharing. The encoder outputs $\mathbf{h}_x = E_x(x) \in \mathbb{R}^d$ and $\mathbf{h}_y = E_y(y) \in \mathbb{R}^d$ of an image $x$ and its report $y$ follow unknown distributions, so each modality has its own normalizing flow $T_x, T_y : \mathbb{R}^d \to \mathbb{R}^d$, an invertible network trained to map its output to an approximately standard Gaussian latent:
\begin{equation}
  \mathbf{z}_x = T_x(\mathbf{h}_x) \sim \mathcal{N}(\mathbf{0}, \mathbf{I}_d), \qquad \mathbf{z}_y = T_y(\mathbf{h}_y) \sim \mathcal{N}(\mathbf{0}, \mathbf{I}_d).
\end{equation}
The two latents are then tied together dimension by dimension:
\begin{equation}
  \setlength{\arraycolsep}{4pt}
  \begin{pmatrix} \mathbf{z}_x \\ \mathbf{z}_y \end{pmatrix} \sim
  \mathcal{N}\!\left(\mathbf{0}, \begin{pmatrix} \mathbf{I}_d & \mathbf{R} \\ \mathbf{R} & \mathbf{I}_d \end{pmatrix}\right),
  \qquad \mathbf{R} = \mathrm{diag}(\boldsymbol{\rho}) \in \mathbb{R}^{d \times d}, \quad \boldsymbol{\rho} \in [0, 1)^d.
  \label{eq:coupling}
\end{equation}

Each $\rho_k$ quantifies cross-modal dependence along dimension $k$, from strongly coupled
($\rho_k \approx 1$) to weakly coupled ($\rho_k \approx 0$). Eq.~\eqref{eq:coupling} is probabilistic CCA~\cite{bach2005pcca} on the flow latents, used for mutual information~\cite{butakov2024mi} but not as a score. The diagonal form adds no assumption, as each flow's invertible linear layer lets CCA rotate any jointly Gaussian pair to it; we assume only joint Gaussianity after the flows.

{\textbf{The exact PMI score}:} Eq.~\eqref{eq:coupling} fixes the joint distribution, so the score need not be chosen: we use its PMI, the log-ratio of the joint density to the product of the marginals. In closed form,
\begin{equation}
  \begin{gathered}
  s(x, y) = \sum_{k=1}^{d} \Big[ w_k\, z_{x,k} z_{y,k} - \gamma_k \big(z_{x,k}^2 + z_{y,k}^2\big) - \tfrac{1}{2} \log(1 - \rho_k^2) \Big], \\
  w_k = \frac{\rho_k}{1 - \rho_k^2}, \qquad \gamma_k = \frac{\rho_k^2}{2(1 - \rho_k^2)}.
  \end{gathered}
  \label{eq:pmi}
\end{equation}

Each flow acts on one modality, so its Jacobian cancels and $s$ is also the PMI of $\mathbf{h}_x$ and $\mathbf{h}_y$. The score is zero when the joint and independent densities coincide  and the image says nothing about the report, averages to the mutual information over matched pairs, ignores uncoupled dimensions, and needs no temperature, as the correlations set the logit scale.

\begin{proposition}[Reduction to cosine]\label{prop:cosine}

If all correlations are equal and positive and the latents have fixed norms, $s$ ranks pairs exactly
as cosine similarity does, as its quadratic and log terms become constant. Gaussian latents have no fixed norm, so this is a reduction, not containment.
\end{proposition}

{\textbf{Training GC-CLIP}:} The PMI is a usable score only once the flows and $\boldsymbol\rho$ are fitted, so we train them with two losses.
For ranking, we use the symmetric InfoNCE loss~\cite{radford2021clip,oord2018cpc} over a batch of $B$ matched pairs, with the PMI as logits:
\begin{equation}
  \mathcal{L}_{\mathrm{NCE}} = -\frac{1}{2B} \sum_{i=1}^{B} \left[ \log \frac{e^{s(x_i, y_i)}}{\sum_{j} e^{s(x_i, y_j)}} + \log \frac{e^{s(x_i, y_i)}}{\sum_{j} e^{s(x_j, y_i)}} \right].
\end{equation}

To fit the data, as the concept analysis requires, we add each pair's negative log-likelihood under Eq.~\eqref{eq:coupling}:
\begin{equation}
  \begin{gathered}
  \mathcal{L}_{\mathrm{NLL}} = -\frac{1}{B} \sum_{i=1}^{B} \Big[ \log \mathcal{N}(\mathbf{z}_{x,i}; \mathbf{0}, \mathbf{I}_d)\, \mathcal{N}(\mathbf{z}_{y,i}; \mathbf{0}, \mathbf{I}_d) + s(x_i, y_i) \\
  \hspace{12em} + \log \left|\det J_{T_x}(\mathbf{h}_{x,i}) \det J_{T_y}(\mathbf{h}_{y,i})\right| \Big], \\
  \mathcal{L} = \mathcal{L}_{\mathrm{NCE}} + \frac{\beta}{2d}\, \mathcal{L}_{\mathrm{NLL}},
  \end{gathered}
\end{equation}

where $J_T$ is a flow's Jacobian and $\beta$ weights the likelihood. Under the model, $s$ is the exact PMI. While InfoNCE optimizes discriminative alignment, the likelihood fits the joint distribution underlying the score, on which subsequent feature interpretation relies. Its gradient to the encoders is stopped, as they could lower it simply by shrinking their outputs.

Each flow is one activation normalization~\cite{kingma2018glow} and one invertible linear layer followed by $L$ affine coupling layers~\cite{dinh2017realnvp}; each correlation is a sigmoid of a free parameter scaled by $\rho_{\max}$. 

A ridge CCA of the encoder outputs on validation pairs initializes the linear layers and correlations, so training starts from the dependence the encoders already share; test data are never seen. The fitted $\boldsymbol\rho$ is kept: the next stages use it to decide which image directions text can describe.

{\textbf{Sparse autoencoder for GC-CLIP}:} $\boldsymbol\rho$ says which dimensions are shared, but a single dimension rarely corresponds to a single finding, so to find the concepts the space encodes, a sparse autoencoder (SAE)~\cite{cunningham2024sae} breaks each image latent into a few active directions:
\begin{equation}
  \mathbf{f} = \mathrm{ReLU}\big(\mathbf{W}_{\mathrm{enc}}(\mathbf{z}_x - \mathbf{b}) + \mathbf{b}_{\mathrm{enc}}\big), \qquad
  \hat{\mathbf{z}}_x = \sum_{j=1}^{M} f_j\, \mathbf{a}_j + \mathbf{b},
\end{equation}

for $M$ features, with activations $f_j$ and decoder columns, or atoms, $\mathbf{a}_j$.

Unit-length atoms are a convenience, not a property of the data; following probabilistic sparse coding~\cite{olshausen1996sparse}, we place a zero-mean Gaussian prior on the decoder weights, so that with Gaussian noise and a Laplace prior on activations the MAP estimate minimizes
\begin{equation}
  \mathcal{L}_{\mathrm{SAE}} = \|\mathbf{z}_x - \hat{\mathbf{z}}_x\|^2 + \lambda_1 \|\mathbf{f}\|_1 + \lambda_{\mathrm{dec}} \sum_{j=1}^{M} \|\mathbf{a}_j\|^2. 
  \label{eq:sae}
\end{equation}

The decoder prior and sparsity penalty jointly control the decoder--activation scaling ambiguity, allowing feature-dependent atom lengths through soft regularization; $\lambda_{\mathrm{dec}}$ is a hyperparameter.

We also apply the prior to a TopK SAE~\cite{makhzani2014ksparse,gao2025scaling}, which keeps the $m$ largest pre-activations and has no $\ell_1$ term, with an auxiliary dead-feature loss.

{\textbf{Which features can be named}:} SAE atoms may capture both shared and modality-specific variation. The coupling quantifies how much variance
along each image direction text predicts. Under the Gaussian model,
$\mathbb{E}[\mathbf{z}_x \mid \mathbf{z}_y]
= \mathbf{R}\mathbf{z}_y$.
For a unit direction $\mathbf{u}$, the total projected variance is one, so the explained-variance fraction is
$\nu(\mathbf{u}) =
\operatorname{Var}(\mathbb{E}[\mathbf{u}^\top
\mathbf{z}_x \mid \mathbf{z}_y])
= \sum_k \rho_k^2 u_k^2$.
A uniformly random unit direction has expected explained variance $\bar{\rho^2}$, so feature $j$ is \emph{nameable} if its normalized atom exceeds it:

\begin{equation}
  \nu_j = \frac{\|\mathbf{R}\, \mathbf{a}_j\|^2}{\|\mathbf{a}_j\|^2} \;>\; \bar{\rho^2} = \frac{1}{d}\sum_{k=1}^{d} \rho_k^2 .
\end{equation}
It uses only the decoder and correlations: no additional text, labels or manually tuned threshold.

{\textbf{Naming a feature}:}

Each nameable atom then receives one name, the concept whose match with an image grows fastest along its atom, a rate the PMI gives in closed form. Concept $c$ is represented by $\boldsymbol{\mu}_c \in \mathbb{R}^d$, the mean of $T_y(E_y(\cdot))$ over up to 100 training-report sentences affirming $c$ (no negation or uncertainty); 
differentiating Eq.~\eqref{eq:pmi} along $\mathbf{a}_j$ and dropping terms independent of the candidate concept gives
\begin{equation}
  \boxed{\, c_j^* = \arg\max_c\; \mathbf{a}_j^\top \mathrm{diag}(\mathbf{w})\, \boldsymbol{\mu}_c \,}, \qquad \mathbf{w} = (w_1, \dots, w_d).
  \label{eq:naming}
\end{equation}

Uncoupled dimensions do not contribute to naming. Each image is described by the distinct names of its top 35 active nameable features, ranked by activation times atom length. The names go to the report check in Sec.~\ref{sec:results}.

\section{Results and Discussion}
\label{sec:results}

We first describe the training and implementation details for GC-CLIP and the baseline methods, then present the main results.

{\textbf{Training.}} All models are trained on the official MIMIC-CXR split~\cite{johnson2019mimiccxr} with CXR-CLIP's data pipeline, encoders (ImageNet-initialized ResNet-50~\cite{he2016resnet} and ClinicalBERT~\cite{alsentzer2019clinicalbert}, projected to $d = 512$) and schedule (AdamW, weight decay $10^{-4}$, 15 epochs at batch 256, one warm-up epoch, cosine decay, best validation R-sum). GC-CLIP uses $L= 8$ couplings of width 512, $\rho_{\max} = 0.98$, $\beta = 0.3$, CCA ridge 1, and learning rates $5\times10^{-5}$, $10^{-4}$ and $10^{-3}$ for the encoders, flows and correlations. Each SAE ($M = 4096$, $\lambda_1 = 3\times10^{-3}$, $\lambda_{\mathrm{dec}} = 3.4\times10^{-6}$) is trained with Adam on the model's MIMIC-CXR training image latents ($2\times10^{5}$ steps, batch 4096, learning rate $5\times10^{-5}$); the unit-norm SAE replaces the prior by the norm constraint. All spaces and the judge share a \emph{concept bank}: the 5,233 of 10,670 terms (UMLS~\cite{bodenreider2004umls}, open lists) affirmed in $\ge 50$ training-report sentences.

{\textbf{Baselines.}} Each baseline keeps GC-CLIP's encoders, data and schedule. CLIP provides the conventional cosine-based baseline; CXR-CLIP~\cite{you2023cxrclip}, the strong-est chest X-ray method that changes only the objective (adding image--image and text--text terms with its published weights), tests whether modeling sharing helps more than extra loss terms;  and the +\,CCA rows test whether linear coupling fitted to frozen embeddings without flows suffices. Methods that change the encoder, data or unit of alignment~\cite{huang2021gloria,wang2022medclip,zhang2023biomedclip}, or that need labels or leave no single embedding for an SAE (Table~\ref{tab:properties}), would confound the comparison. For naming, the baselines use MedConcept's label-free cosine pipeline~\cite{haque2026medconcept}: the SAE runs on L2-normalized embeddings, each feature takes the concept with the highest cosine to its atom, and all active features are ranked. All spaces share the SAE recipe, concept bank and name count, each with both decoders.

{\textbf{Alignment evaluation.}} Retrieval asks whether an image's own report ranks first: R@$K$ is the percentage of queries whose pair is in the top $K$, and R-sum adds R@1, R@5 and R@10 in both directions. In distribution we use the 2,725 MIMIC-CXR test studies, one frontal image each. Zero-shot, Open-I~\cite{demner2016openi} tests another site and reporting style, ranking 3,826 images against 2,656 distinct reports (a report is found if any of its images is), and CheXpert~\cite{irvin2019chexpert} tests expert-labeled findings: on 202 frontal images of its 234 validation studies, five findings $X$ are scored by $s(x, \text{``}X\text{''}) - s(x, \text{``No }X\text{''})$ with CXR-CLIP's prompts (cosine for baselines), with mean AUROC. Paired bootstraps over test cases (Holm-corrected) and Welch $t$-tests over three seeds cover test and training variation.

{\textbf{Naming evaluation.}} With no ground-truth names, we check names against the report. Following MedConcept~\cite{haque2026medconcept}, the report of image $x$ is reduced to the concepts $\mathcal{C}(x)$ it affirms, and MedGemma 1.5 (4B)~\cite{sellergren2026medgemma15}, run locally without image or model scores, judges each name $c$ in the image's set $\mathcal{S}(x)$: $J(c, \mathcal{C}(x))$ is Present if $c$ has an anatomical or clinical link to a concept in $\mathcal{C}(x)$, Absent if it has none, and Uncertain if it is plausible but not derivable. Over studies $\mathcal{D}$, the rate of verdict $v$ is
\begin{equation}
r_v = \frac{1}{|\mathcal{D}|} \sum_{x \in \mathcal{D}} \frac{1}{|\mathcal{S}(x)|} \sum_{c \in \mathcal{S}(x)} \mathbb{1}\big[J(c, \mathcal{C}(x)) = v\big], \qquad v \in \{\text{P}, \text{A}, \text{U}\}.
\label{eq:present}
\end{equation}
$\mathcal{D}$ is 1,000 MIMIC-CXR validation studies or 1,000 held-out studies each from Open-I and ReXGradient~\cite{zhang2025rexgradient}; we use one model per space, three SAE seeds and paired permutation tests over images (Holm-corrected).

If per-dimension sharing is the missing quantity, modeling it should pay off in three places: the learned coupling should align images and reports better than cosine with the same encoders (Sec.~\ref{sec:res-alignment}), its names should be supported by reports more often (Sec.~\ref{sec:res-naming}), and the features it calls nameable should be the ones tied to clinical findings (Sec.~\ref{sec:res-nameability}).

\vspace{-1em}
\subsection{Multimodal alignment}
\label{sec:res-alignment}

Cosine similarity combines dimensions without explicitly accounting for how strongly each is shared between image and report. Weighting dimensions by their cross-modal dependence should improve the ranking of matched pairs and retain this advantage on unseen data. Table~\ref{tab:retrieval} shows both.
GC-CLIP retrieves better than both baselines on every metric and in both directions (Table~\ref{tab:retrieval}), with a MIMIC-CXR R-sum $18.0$ points above CLIP's, $95\%$ CI $[14.9, 21.1]$. The gain persists zero-shot, by $6.0$ R-sum points on Open-I, CI $[4.1, 7.9]$, and $0.015$ CheXpert AUROC, CI $[0.005, 0.026]$, and is larger still against CXR-CLIP. Each difference holds over test cases, $p_{\mathrm{Holm}} \le 0.017$, and across training seeds in a Welch $t$-test, with $p = 0.004$, $p < 0.001$ and $p = 0.041$ on MIMIC-CXR, Open-I and CheXpert against CLIP and $p < 0.001$, $p < 0.001$ and $p = 0.018$ against CXR-CLIP.
Modeling per-dimension sharing thus improves alignment both in and out of distribution.

\begin{table}[!htb]
\vspace{-1em}
\centering
\caption{Multimodal alignment in distribution on the MIMIC-CXR test set and zero-shot on Open-I retrieval and CheXpert classification; mean $\pm$ s.d.\ over three training seeds. R-sum adds R@1, R@5 and R@10 in both directions. ``+\,CCA'' fits the coupling after training by ridge CCA on the frozen embeddings and scores with Eq.~\eqref{eq:pmi}. Our CXR-CLIP matches its published image-to-report R@10, $59.5$ against $59.2$~\cite{you2023cxrclip}.}
\label{tab:retrieval}
\renewcommand{\arraystretch}{1.2}
\resizebox{\textwidth}{!}{%
\begin{tabular}{|l|c|c|c|c|c|c|c|c|c|}
\hline
\multirow{3}{*}{Model} & \multicolumn{7}{c|}{In distribution: MIMIC-CXR test} & \multicolumn{2}{c|}{Zero-shot} \\
\cline{2-10}
 & \multicolumn{3}{c|}{Image $\to$ report} & \multicolumn{3}{c|}{Report $\to$ image} & MIMIC & Open-I & CheXpert \\
\cline{2-10}
 & R@1 & R@5 & R@10 & R@1 & R@5 & R@10 & R-sum & R-sum & AUROC \\
\hline
CXR-CLIP & $21.9$ & $47.5$ & $59.5$ & $21.3$ & $48.2$ & $60.5$ & $259.0\pm2.9$ & $59.9\pm0.8$ & $0.827\pm0.003$ \\
\hline
CXR-CLIP\,+\,CCA & $21.5$ & $48.2$ & $59.6$ & $21.1$ & $48.2$ & $60.5$ & $259.0\pm2.1$ & $60.0\pm0.2$ & -- \\
\hline
CLIP & $22.1$ & $48.7$ & $61.1$ & $21.6$ & $49.3$ & $61.8$ & $264.7\pm3.7$ & $61.9\pm0.5$ & $0.834\pm0.005$ \\
\hline
CLIP\,+\,CCA & $21.8$ & $47.9$ & $59.3$ & $20.8$ & $47.1$ & $59.7$ & $256.6\pm2.1$ & $61.7\pm1.5$ & -- \\
\hline
GC-CLIP & $\mathbf{24.0}$ & $\mathbf{52.1}$ & $\mathbf{64.3}$ & $\mathbf{24.6}$ & $\mathbf{52.8}$ & $\mathbf{64.9}$ & $\mathbf{282.7}\pm2.5$ & $\mathbf{67.9}\pm0.3$ & $\mathbf{0.849}\pm0.007$ \\
\hline
\end{tabular}}
\vspace{-1em}
\end{table}

If per-dimension dependence alone explains this gain, fitting a linear coupling to pretrained embeddings should recover it. However, ridge CCA without flows on frozen CLIP or CXR-CLIP embeddings, with the ridge chosen on validation, lowers CLIP's R-sum and leaves CXR-CLIP's unchanged. These results suggest that jointly learning the representations and coupling provides benefits beyond post-hoc linear fitting. Within GC-CLIP, retrieval relies on the learned weights: replacing every correlation by their mean drops R-sum from $282.7$ to $216.4$, below CLIP; because the latent norms are not fixed, this is not the setting of Proposition~\ref{prop:cosine}, so it shows reliance on the learned weights rather than a verdict on equal weighting. The learned sharing is concentrated: only $12$ to $14$ of the $512$ correlations exceed $0.1$, and these $16$ strongest dimensions alone give an R-sum of $121.9$, $43\%$ of the full score, against $12.8$ for $16$ random ones; the many weak dimensions supply the rest.

The score is the exact PMI only if the latents follow Eq.~\eqref{eq:coupling}, so we checked how far they do in the $16$ strongest dimensions. Once standardized, the test marginals are close to Gaussian in shape, with a median Kolmogorov--Smirnov distance of $0.03$ to $0.04$ against a sampling-noise level of $0.026$, and the learned correlations rank the dimensions as the empirical image--text correlations of the test latents do, with Spearman correlation $0.84$ on every seed. The magnitudes are less exact: the marginals are shifted and rescaled, with unstandardized distances of $0.20$ to $0.32$, as on validation, the residual variance of $z_{y,k} - \rho_k z_{x,k}$ is about four times $1-\rho_k^2$, and the learned correlations understate the empirical ones by a median of $0.39$. The score is thus the exact PMI of an approximation that identifies which dimensions are shared, and the gains above are obtained despite the remaining mismatch.

\vspace{-1em}
\subsection{Concept naming}
\label{sec:res-naming}

\begin{table}[t]
\centering
\caption{MedGemma verdicts on each image's top $35$ names, in \%, mean over three SAE seeds, for a ReLU+$\ell_1$ and a TopK SAE with $m=64$. P: Present, higher is better; A: Absent, lower is better; the rest are Uncertain. Bold: best per dataset within each SAE block. MIMIC-CXR validation studies ; Open-I and ReXGradient are held out. TopK rows use the studies that all four TopK models name: $865$, $835$ and $843$ of $1{,}000$ on MIMIC-CXR, Open-I and ReXGradient.  GC-CLIP with the prior names a study only if one of its active features is nameable, and about $7\%$ of studies have none.}
\label{tab:naming}
\renewcommand{\arraystretch}{1.2}
\resizebox{\textwidth}{!}{%
\begin{tabular}{|l|l|l|c|c|c|c|c|c|}
\hline
\multirow{2}{*}{SAE} & \multirow{2}{*}{Space} & \multirow{2}{*}{Decoder (naming)} & \multicolumn{2}{c|}{MIMIC-CXR} & \multicolumn{2}{c|}{Open-I} & \multicolumn{2}{c|}{ReXGradient} \\
\cline{4-9}
 & & & P & A & P & A & P & A \\
\hline
\multirow{6}{*}{ReLU+$\ell_1$} & \multirow{2}{*}{CXR-CLIP} & unit-norm (cosine) & $68.9$ & $24.9$ & $55.2$ & $38.6$ & $63.1$ & $30.6$ \\
\cline{3-9}
 & & Gaussian prior (cosine) & $68.3$ & $25.6$ & $58.3$ & $34.8$ & $63.3$ & $30.1$ \\
\cline{2-9}
 & \multirow{2}{*}{CLIP} & unit-norm (cosine) & $73.7$ & $20.6$ & $63.2$ & $30.2$ & $69.1$ & $25.0$ \\
\cline{3-9}
 & & Gaussian prior (cosine) & $67.6$ & $26.6$ & $60.5$ & $33.9$ & $65.6$ & $28.4$ \\
\cline{2-9}
 & \multirow{2}{*}{GC-CLIP} & unit-norm (PMI) & $73.8$ & $20.7$ & $64.9$ & $30.8$ & $70.5$ & $24.9$ \\
\cline{3-9}
 & & Gaussian prior (PMI) & $\mathbf{75.8}$ & $\mathbf{18.8}$ & $\mathbf{69.3}$ & $\mathbf{26.3}$ & $\mathbf{74.7}$ & $\mathbf{20.2}$ \\
\hline
\multirow{4}{*}{TopK} & CXR-CLIP & unit-norm (cosine) & $69.1$ & $24.6$ & $62.4$ & $30.7$ & $66.7$ & $26.9$ \\
\cline{2-9}
 & CLIP & unit-norm (cosine) & $69.1$ & $25.3$ & $\mathbf{64.7}$ & $28.0$ & $66.8$ & $26.8$ \\
\cline{2-9}
 & \multirow{2}{*}{GC-CLIP} & unit-norm (PMI) & $70.6$ & $23.1$ & $49.5$ & $40.3$ & $61.6$ & $29.0$ \\
\cline{3-9}
 & & Gaussian prior (PMI) & $\mathbf{75.4}$ & $\mathbf{17.1}$ & $60.5$ & $\mathbf{22.4}$ & $\mathbf{68.2}$ & $\mathbf{19.6}$ \\
\hline
\end{tabular}}
\vspace{-1em}
\end{table}

Because GC-CLIP names only the features that text explains, and names them along the dimensions that text predicts, we expected the report to support its names more often than those of a cosine space. Table~\ref{tab:naming} confirms this: with the full pipeline of Gaussian-prior SAE, nameability selection and PMI naming, GC-CLIP has the highest Present and the lowest Absent rate of all ReLU+$\ell_1$ rows on every dataset, and its lead is largest on the held-out ones (Table~\ref{tab:naming}). Against CLIP in its standard unit-norm form, the Present rate rises by $2.1$ points on MIMIC-CXR and by $6.1$ and $5.6$ points on Open-I and ReXGradient, $p_{\mathrm{Holm}} \le 0.009$. This advantage relies on nameability selection enabled
by the learned coupling, without which GC-CLIP trails CLIP (Sec.~\ref{sec:res-nameability}).

To assess whether this advantage comes from the coupled space alone or its interaction with the Gaussian prior,
we evaluate both decoder formulations in every space using the ReLU+$\ell_1$ SAE. The prior raises GC-CLIP's Present rate on every dataset, $p_{\mathrm{Holm}} \le 0.021$, but helps consistently only in the coupled space: it lowers CLIP's on every dataset and raises CXR-CLIP's only on Open-I, by $3.1$ points, each $p_{\mathrm{Holm}} < 0.001$;
conversely, with unit-norm decoders, GC-CLIP's names are no better than CLIP's after correction. The naming advantage thus arises from the coupled space and the prior together.

Since the prior acts on the decoder, we test whether its benefit extends beyond $\ell_1$ sparsity. On a
TopK SAE it again raises GC-CLIP's Present rate on every dataset, by $4.8$ to $11.0$ points on common
studies, $p_{\mathrm{Holm}} < 0.001$. GC-CLIP leads both baselines on MIMIC-CXR and ReXGradient, with the
lowest Absent rate on all three datasets. Its lower Present rate on Open-I reflects more Uncertain
verdicts rather than more unsupported names.

\subsection{Which features get named}
\label{sec:res-nameability}

Nameability measures how much of a feature text explains, so the features it selects should be the ones tied to clinical findings. Because the test of Sec.~\ref{sec:method} reads only the decoder and the correlations, we can check this against labels it never saw. On $40{,}000$ frontal MIMIC-CXR training images, we scored each active feature, one that fires on at least $50$ images, by how well its activation separates any of the $12$ CheXbert~\cite{smit2020chexbert} findings other than support devices. Features tied to findings are strongly enriched among the nameable ones: $70\%$ of the $50$ most associated features pass the test, against $18\%$ of active features overall, and $\nu_j$ rises with the association across features (Table~\ref{tab:nameability}a). A test built only from the dependence structure thus selects features enriched for clinical findings.

\begin{table}[!thb]
\centering
\caption{Nameability in GC-CLIP with the Gaussian-prior SAE. (a) Agreement with CheXbert findings that naming never sees, on $40{,}000$ training images with one SAE seed; descriptive. (b) Present rate in \% when each image is explained by all its top features or only its top nameable ones, over three SAE seeds; all gains $p_{\mathrm{Holm}} < 0.01$.}
\label{tab:nameability}
\renewcommand{\arraystretch}{1.2}
\setlength{\tabcolsep}{4pt}
\begin{minipage}[t]{0.335\textwidth}
\centering
\small\begin{tabular}{|l|c|}
\hline
\multicolumn{2}{|c|}{(a) Clinical association} \\
\hline
Measure & Value \\
\hline
Nameable, active & $18\%$ \\
\hline
Nameable, top-$50$ & $70\%$ \\
\hline
Spearman, $\nu_j$ & $0.47$ \\
\hline
\end{tabular}
\end{minipage}%
\hspace{0.01\textwidth}%
\begin{minipage}[t]{0.645\textwidth}
\centering
\small\begin{tabular}{|l|c|c|c|}
\hline
\multicolumn{4}{|c|}{(b) Present rate, \%} \\
\hline
Features & MIMIC-CXR & Open-I & ReXGradient \\
\hline
All & $67.3$ & $61.8$ & $65.5$ \\
\hline
Nameable & $\mathbf{75.8}$ & $\mathbf{69.3}$ & $\mathbf{74.7}$ \\
\hline
Gain & $+8.5$ & $+7.5$ & $+9.2$ \\
\hline
\end{tabular}
\end{minipage}
\vspace{-1em}
\end{table}

If nameability selects what reports describe, explaining images by nameable features alone should raise the Present rate. It rises on each dataset, by $7.5$ to $9.2$ points, with the space, SAE and naming rule fixed (Table~\ref{tab:nameability}b), and on MIMIC-CXR at each of seven prior strengths we used. Selection is what turns the coupled space into better names: without it, GC-CLIP's names trail CLIP's on all three datasets, and with it they lead.

\begin{figure}[t]
\centering
\includegraphics[width=0.80\textwidth]{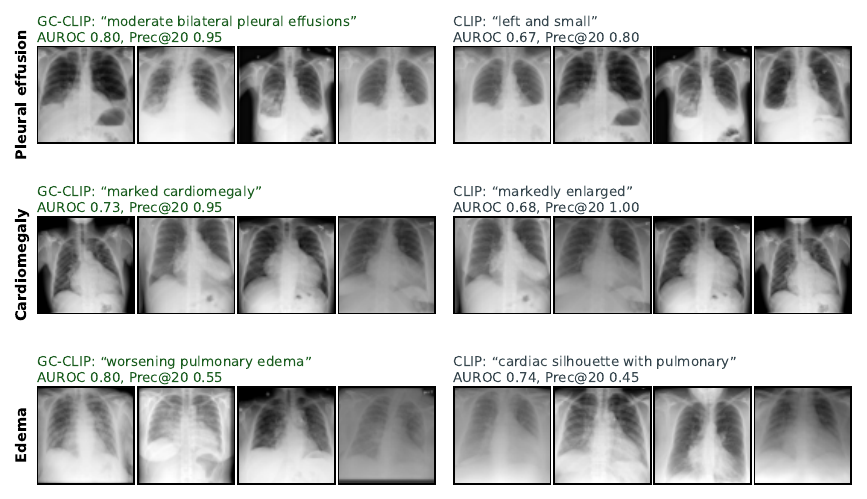}
\caption{Feature most predictive of each finding, by CheXbert AUROC on MIMIC-CXR training images, in GC-CLIP on the left and CLIP on the right, with its name and its four most activating Open-I images. Prec@20: share of the $20$ most activating Open-I images with the finding in their MeSH labels, against base rates of $0.04$, $0.09$ and $0.01$. One SAE seed; values are descriptive.}
\label{fig:findings}
\vspace{-2em}
\end{figure}

Since GC-CLIP's naming rule weighs only the dimensions that text predicts, we expected its names to be more specific than those read off a cosine space. A cosine name must match the whole atom, including directions that only the image carries and reports never describe, whereas the PMI name ignores those directions (Eq.~\eqref{eq:naming}) and so should match what a report would say. Fig.~\ref{fig:findings} shows pleural effusion, cardiomegaly and edema. In both spaces the selected feature fires mostly on images with the finding, far above its base rate, so both models have found the finding; what differs is what they call it. GC-CLIP names its features ``moderate bilateral pleural effusions'', ``marked cardiomegaly'' and ``worsening pulmonary edema'', whereas CLIP's names are fragments such as ``left and small'' or ``cardiac silhouette with pulmonary'', which a reader could not map to a finding without seeing the images.

For the other three findings (pneumothorax, consolidation, atelectasis), GC-CLIP's strongest feature carries another finding's name, and over all six findings the ten strongest features mention the finding less often for GC-CLIP than for the baselines ($25\%$ against $35\%$ for CLIP and $50\%$ for CXR-CLIP). These are shared features, not wrong names: findings that appear together share features, and the feature named ``tubes in place'' tracks pneumothorax (AUROC $0.81$) far better than support devices ($0.58$). GC-CLIP thus gives each feature the name of one finding it tracks, which makes its names specific but leaves fewer findings named.

\textit{\textbf{Limitations.}} The score is exact under the fitted Gaussian model, but its agreement with data PMI depends on distributional fit. Although standardized marginals are close to Gaussian in shape, the learned correlations underestimate empirical ones, and residual variance exceeds the model prediction fourfold
(Sec.~\ref{sec:res-alignment}). Nameability inherits the same linear-Gaussian assumptions and calibration
limitations, as it measures how much of a feature the coupling explains rather than establishing semantic
nameability directly. Naming also assumes that the concept bank contains a fitting name for every nameable
feature. Finally, report-based judging assumes that reported concepts reflect image findings, that names
are matched to concepts as a radiologist would, and that each verdict is independent of other names being judged; the first assumption can fail for unreported findings. Although the formulation is modality-agnostic, our empirical validation is restricted to chest radiographs.
\vspace{-1em}

\section{Conclusion}
We introduced GC-CLIP, which replaces CLIP's prescribed cosine similarity with the exact PMI of a learned Gaussian-coupled model. Modality-specific normalizing flows and learned correlations explicitly model dimension-wise cross-modal dependence. Trained with the same encoders, data and schedule, GC-CLIP improves
multimodal alignment over CLIP and CXR-CLIP, both in distribution and zero-shot, despite imperfect distributional fit. These gains are not recovered by post-hoc linear coupling. The same learned correlations enable an analytical nameability criterion and a closed-form semantic naming rule. Together with a
Gaussian decoder prior, nameability selection yields more report-supported names than CLIP, revealing the importance of identifying which features language can describe before assigning names. Although validated on chest radiographs, GC-CLIP's formulation is independent of the imaging domain, providing a general framework for dependence-aware multimodal alignment and semantic interpretation.

\paragraph{\textbf{Use of AI tools.}}
During the preparation of this manuscript, the authors utilized AI-based tools for improving written expression, checking grammar, refining manuscript passages, and generating internal comments on drafts. All content was subsequently reviewed by the authors, who retain full
responsibility for the final manuscript and its scientific claims.

\bibliographystyle{splncs04}
\bibliography{mybibliography}

\end{document}